\pdfoutput=1
\documentclass[letterpaper]{article} 
\usepackage{aaai2027}  
\usepackage[hyphens]{url}  
\usepackage{graphicx} 
\usepackage{natbib}  
\usepackage{caption} 
\usepackage{algorithm}
\usepackage{algorithmic}

\usepackage{amssymb}
\usepackage{amsmath}
\usepackage{amsthm}

\newtheorem{theorem}{Theorem}
\newtheorem{lemma}{Lemma}
\newtheorem{corollary}{Corollary}
\newtheorem{proposition}[theorem]{Proposition}

\DeclareMathOperator{\Var}{Var}
\DeclareMathOperator{\Cov}{Cov}
\DeclareMathOperator{\tr}{tr}

\usepackage{newfloat}
\usepackage{listings}
\DeclareCaptionStyle{ruled}{labelfont=normalfont,labelsep=colon,strut=off} 
\floatstyle{ruled}
\newfloat{listing}{tb}{lst}{}
\floatname{listing}{Listing}

\usepackage{booktabs}

\title{ALPS: Annealed Local Penalties for Efficient Sobolev Regularization \\on Implicit Neural Representations}
\author{
    Richard F. M. Lim\corresponding,
    Jeová Farias Sales Rocha Neto
}
\affiliations{
    Bowdoin College
    \\

    255 Maine Street\\
    Brunswick, ME 04011 USA\\
    rlim@bowdoin.edu, j.farias@bowdoin.edu
}

\begin{document}

\maketitle

\begin{abstract}
Implicit neural representations (INRs) fit a signal with a coordinate network
that can be evaluated between data points. However, on noisy signals, they eventually
fit the noise. Penalizing the network's input gradient via Sobolev
regularization prevents this, but computing the penalty by automatic
differentiation requires expensive double backpropagation. Noise- and local variance-based approximation methods exist, but static cluster sizes risk over-regularization in early training. To remedy this, we introduce Annealed Local Penalties for Efficient Sobolev Regularization (ALPS), which approximates gradient norms via the variance of the network's output over neighborhoods, and shrinks these neighborhoods during training.
We prove that, as the clusters shrink, the penalty converges to the network's
Dirichlet energy (weighted by cluster covariance) uniformly over compact sets of anchors and for any cluster
law with finite second moment. We test ALPS on noisy image INRs as learned by a SIREN network. Our results show that ALPS strongly mitigates overfitting compared to unregularized networks and achieves similar or stronger performance against standard Sobolev regularization techniques. When early-stopped, it achieves similar performance to early-stopped networks without a Sobolev penalty, avoiding the degraded early-stopping performance of fixed-size neighborhood penalties.
\end{abstract}

\begin{links}
    \link{Code}{https://github.com/rlim-fm/alps}
\end{links}

\section{Introduction}

An implicit neural representation (INR) parameterizes a discrete signal in
the weights of a coordinate network. For an RGB image, this is a map from a
pixel coordinate to a color,
$f_\theta\colon\mathbb{R}^2\to\mathbb{R}^3$~\citep{sitzmann2020siren,saragadam2023wire,essakine2025}.
Since $f_\theta$ is a continuous network, it can be differentiated and
evaluated anywhere, for example to upsample the image. Much INR research
therefore seeks architectures that fit fine, high-frequency
detail~\citep{sitzmann2020siren,saragadam2023wire}. On noisy data, this
capacity becomes a liability; a network trained to convergence learns the
noise, and its gradients and upsampled outputs are no longer
useful~\citep{essakine2025}.

Neural networks fit the low-frequency components of a target before the
high-frequency ones~\citep{rahaman2019spectral,tancik2020fourier,xu2023linr}. Therefore, an effective measure against overfitting is to stop training when the signal has been learned but not the noise~\citep{kim2022zeroshot}. However, knowing how early to stop with certainty requires the clean signal itself: an oracle.

A Sobolev penalty can achieve similar results without oracle early stopping. We
penalize the squared $H^1$ seminorm $|f|_{H^1}^2=\int\|\nabla f\|^2$, also known as the \emph{Dirichlet energy}. Most of a signal varies smoothly, while fitted noise
adds sharp spikes that raise the gradient. The penalty is usually computed by
automatic differentiation, which is exact but differentiates through the
input gradient, requiring expensive double
backpropagation~\citep{drucker1992double,gulrajani2017wasserstein,varga2018gradientreg}.
Perturbation methods approximate a gradient penalty by comparing outputs at nearby inputs, whether implicitly by adding noise~\citep{bishop1995tikhonov, zheng2016stability} or by explicitly approximating the gradient using secant lines/planes~\citep{finlay2021scaleable}. While they are computationally cheaper, these methods use a static perturbation scale. The penalty, therefore, acts as a static low-pass filter, aggressively regularizing before the network has fit the signal. This results in over-regularization that risks smoothing away genuine
detail. We want a penalty that uses computationally cheap approximations and allows early fitting to the signal.

Coarse-to-fine schedules are a natural candidate. Curriculum learning
orders training from easy to hard examples~\citep{bengio2009curriculum}, and
BARF anneals the positional-encoding frequencies of a coordinate network from
low to high, so that coarse structure is fit before fine
detail~\citep{lin2021barf}. We apply the same idea to the regularizer, starting with large neighborhoods that align global features (e.g. the color palatte of an image) and gradually shrinking the neighborhood to align fine, local details.

\paragraph{Contributions.}
(1) We introduce \emph{Annealed Local Penalties for Sobolev regularization}
(ALPS; Algorithm~\ref{alg:alps}): the variance of the network's output over
small clusters around unlabeled anchors, whose size is annealed during
training, so that it spares fine detail early and penalizes noise late. It needs only forward evaluations, no labels, and can be placed
anywhere in the input domain.

(2) We prove that as the clusters shrink the ALPS penalty converges to the cluster covariance-weighted
squared gradient magnitude uniformly over compact sets of anchors, and on
average to the cluster covariance-weighted Dirichlet energy, for any anchor law and any cluster law with
finite second moment (Theorem~\ref{thm:alps}). This provides theoretical scaffolding for this general schema of approximate Sobolev regularization and opens the door to future work on non-uniform anchor sampling and non-Gaussian neighborhoods.

\begin{figure}[tb]
\centering
\includegraphics[width=0.98\columnwidth]{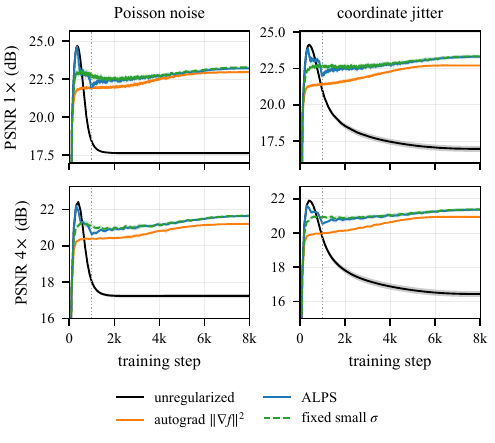}
\caption{PSNR against the clean parrot image at $1\times$ (top) and $4\times$
(bottom) over training, under Poisson noise (left) and coordinate jitter
(right), mean $\pm$ standard deviation over 10 seeds. Autograd:
$\lambda=10^{-3}$. ALPS and fixed small $\sigma$: $\lambda=10^{-4}$, $M=16$;
ALPS reaches its final $\sigma$ at the dotted line.}
\label{fig:curves}
\end{figure}

(3) We instantiate a simple version of ALPS and test it on noisy image INRs. On SIREN fits~\citep{sitzmann2020siren} of three images under Gaussian,
Poisson, and coordinate noise, the final epoch of ALPS is 3.3--5.4\,dB
above the unregularized network at $4\times$ and 0.1--1.1\,dB above the best
autograd $H^1$ penalty. It matches a penalty with fixed small scale at the
final epoch, while its best epoch is within 0.03--0.58\,dB of the
oracle-stopped unregularized network (Table~\ref{tab:main},
Figure~\ref{fig:curves}).

\section{Method}

\paragraph{Notation.} The network $f=f_\theta\colon\mathbb{R}^d\to\mathbb{R}^C$
has $C$ output channels $f_c$ and is fit to pixel values $y_i$ at coordinates
$x_i\in\Omega=[0,1]^d$ by a loss function $\mathcal L(\theta)$; $|\Omega|$ is the
Lebesgue measure of $\Omega$. Anchors $a$ are drawn from a probability
measure $\rho$, and a cluster at $a$ with scale $\sigma>0$ is $a+\sigma Z$,
where $Z$ is a random vector in $\mathbb{R}^d$ with
$\mathbb{E}\|Z\|^2<\infty$, $\Sigma=\Cov Z$, and mean per-coordinate variance
$\tau=\tr\Sigma/d$. For numbers
$u_1,\dots,u_n$, $\widehat{\mathbb V}_ju_j=\frac1{n-1}\sum_j(u_j-\bar u)^2$ is
their sample variance.

Under ALPS, the optimizer minimizes the objective:
\begin{equation}\label{eq:objective}
  \mathcal L(\theta)+\lambda\,\widehat P_{\sigma_t}(\theta)
\end{equation}
The scale $\sigma_t$ shrinks with the training step $t$ and
$\widehat P_\sigma$ (Algorithm~\ref{alg:alps}) is an unbiased estimate of
\begin{equation}\label{eq:penalty}
P_\sigma(f)=\frac1C\sum_{c=1}^{C}\mathbb{E}_{a\sim\rho}
\frac{\Var_Z f_c(a+\sigma Z)}{\sigma^2\tau}.
\end{equation}
\begin{algorithm}[tb]
\caption{ALPS penalty at scale $\sigma$}
\label{alg:alps}
\textbf{Input}: anchor law $\rho$, law of $Z$ (with $\tau=\tr\Cov Z/d$), network
$f\colon\mathbb{R}^d\to\mathbb{R}^C$, $M$ anchors, cluster size $n\ge2$, scale $\sigma$\\
\textbf{Output}: unbiased estimate $\widehat P_\sigma$ of $P_\sigma(f)$ in \eqref{eq:penalty}
\begin{algorithmic}[1]
\STATE Draw anchors $a_1,\ldots,a_M\overset{\text{i.i.d.}}{\sim}\rho$
\STATE Draw $Z_{i1},\ldots,Z_{in}$ i.i.d.\ copies of $Z$ and set $x_{ij}=a_i+\sigma Z_{ij}$, for each $i\in[M]$
\STATE \textbf{return} $\widehat P_\sigma=\dfrac1{MC\,\sigma^2\tau}\displaystyle\sum_{i=1}^M\sum_{c=1}^C
  \widehat{\mathbb V}_jf_c(x_{ij})$
\end{algorithmic}
\end{algorithm}

\begin{figure}[tb]
\centering
\includegraphics[width=0.98\columnwidth]{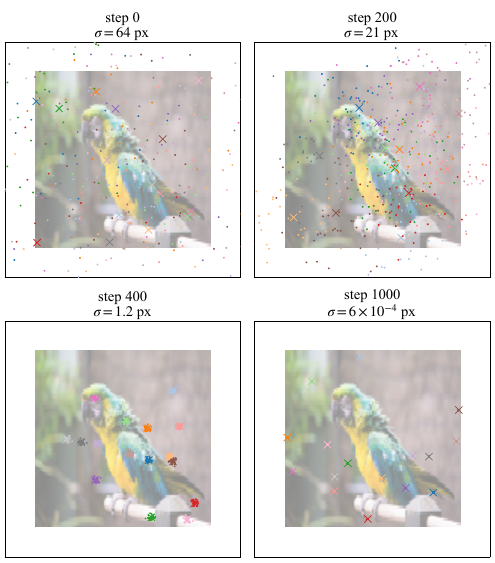}
\caption{Clusters drawn by ALPS (Algorithm~\ref{alg:alps}) at four training
steps. Crosses mark the $M=16$ anchors;
dots are cluster points, one color per anchor. The image shown is the training
image, and $\sigma$ is in units of the pixel spacing.} 
\label{fig:draws}
\end{figure}

In our experiments $\rho=U(\Omega)$ and $Z\sim N(0,I_d)$, so $\tau=1$. The scale follows a cosine in $\log\sigma$ from
$\sigma_0$, about half the image width, to $\sigma_T$, below $10^{-3}$ of a
pixel, over the first $T_a=1000$ of $8000$ steps, and is then held
(Figure~\ref{fig:draws}):
\[
\log\sigma_t=\log\sigma_T+\tfrac12\big(\log\sigma_0-\log\sigma_T\big)
\big(1+\cos(\pi t/T_a)\big).
\]

\begin{theorem}\label{thm:alps}
Let $f\in C^1(\mathbb{R}^d)$ be real-valued with $L=\sup_{\mathbb{R}^d}\|\nabla f\|<\infty$,
and let $Z$ be a random vector in $\mathbb{R}^d$ with $\mathbb{E}\|Z\|^2<\infty$ and
$\Sigma=\Cov(Z)$. Then, as $\sigma\to0$:
(i) for every compact $K\subset\mathbb{R}^d$,
\[\sup_{a\in K}\,\Big|\frac{\Var f(a+\sigma Z)}{\sigma^2}
  -\nabla f(a)^\top\Sigma\,\nabla f(a)\Big|\to0;\]
(ii) for every Borel probability measure $\rho$ on $\mathbb{R}^d$,
\[\frac1{\sigma^2}\int\Var f(a+\sigma Z)\,d\rho(a)
  \to\int\nabla f(a)^\top\Sigma\,\nabla f(a)\,d\rho(a).\]
\end{theorem}

\begin{corollary}\label{cor:gauss}
If each $f_c$ satisfies the hypotheses of Theorem~\ref{thm:alps} and $\tau>0$,
then $P_\sigma(f)\to\frac1{C\tau}\sum_c\int\nabla f_c^\top\Sigma\nabla f_c\,d\rho
=\frac1{C\tau}\int\tr(DF\,\Sigma\,DF^\top)\,d\rho$, where the rows of the
Jacobian $DF$ of $F=(f_1,\dots,f_C)$ are the $\nabla f_c^\top$.
For $Z\sim N(0,I_d)$ and $\rho=U(\Omega)$ the limit is
$\frac1{C|\Omega|}\sum_c|f_c|^2_{H^1(\Omega)}$.
\end{corollary}

\emph{Proof idea.} Split $f$ near $a$ into its tangent plane and a remainder:
$f(a+\sigma Z)=f(a)+\sigma\,\nabla f(a)\cdot Z+\sigma R_{\sigma,a}$. Applying the variance on both sides and dividing by $\sigma^2$,
$\Var f(a+\sigma Z)/\sigma^2=\Var\big(\nabla f(a)\cdot Z+R_{\sigma,a}\big)$.
The tangent term has variance $\nabla f(a)^\top\Sigma\nabla f(a)$, and
$|R_{\sigma,a}|$ is at most $\|Z\|$ times the change of $\nabla f$ over a ball
of radius $\sigma\|Z\|$, which tends to $0$ uniformly on compact sets by
dominated convergence. The full proof is in Appendix~A, and the corollary follows
by dividing by $\tau$ and averaging the channels.
SIREN satisfies the hypotheses: it is infinitely continuously differentiable~\citep{sitzmann2020siren}.

\paragraph{Computational cost.}
The ALPS penalty is a function of ordinary network outputs at $B=Mn$ points. Its training gradient may be derived from the same single backward pass as the
data loss. The autograd penalty is a function of $\nabla_xf$, which must first
be computed by a backward pass whose graph is kept; its gradient in $\theta$
then backpropagates through that graph (double backpropagation), roughly
doubling the work per penalty
point~\citep{griewank2008evaluating,etmann2019closer}. The split $B=Mn$
affects only the noise of the estimate, and a single anchor leaves a variance
lower bound however large $B$ is (Proposition~\ref{prop:estimator},
Appendix~B).

\begin{table*}[tb]
\centering
\footnotesize
\setlength{\tabcolsep}{4pt}
\begin{tabular*}{\textwidth}{@{\extracolsep{\fill}}lrrrrrrrr}
\toprule
 & \multicolumn{2}{c}{Gaussian} & \multicolumn{2}{c}{Poisson} & \multicolumn{2}{c}{Jitter} & \multicolumn{2}{c}{Noise-free} \\
\cmidrule(lr){2-3}\cmidrule(lr){4-5}\cmidrule(lr){6-7}\cmidrule(lr){8-9}
Method & Best & Final & Best & Final & Best & Final & Best & Final \\
\midrule
Unregularized & \textbf{23.18}{\scriptsize$\pm$0.05} & 18.99{\scriptsize$\pm$0.09} & \textbf{22.42}{\scriptsize$\pm$0.08} & 17.25{\scriptsize$\pm$0.09} & \textbf{21.91}{\scriptsize$\pm$0.07} & 16.44{\scriptsize$\pm$0.18} & \textbf{27.26}{\scriptsize$\pm$0.08} & \textbf{27.26}{\scriptsize$\pm$0.08} \\
Autograd, $\lambda=10^{-4}$ & \underline{22.96}{\scriptsize$\pm$0.03} & 21.69{\scriptsize$\pm$0.05} & 22.33{\scriptsize$\pm$0.07} & 19.93{\scriptsize$\pm$0.03} & 21.68{\scriptsize$\pm$0.07} & 20.61{\scriptsize$\pm$0.09} & \underline{25.64}{\scriptsize$\pm$0.04} & \underline{25.64}{\scriptsize$\pm$0.04} \\
Autograd, $\lambda=10^{-3}$ & 21.23{\scriptsize$\pm$0.07} & 21.22{\scriptsize$\pm$0.07} & 21.22{\scriptsize$\pm$0.04} & 21.20{\scriptsize$\pm$0.04} & 20.97{\scriptsize$\pm$0.06} & 20.95{\scriptsize$\pm$0.06} & 21.27{\scriptsize$\pm$0.03} & 21.24{\scriptsize$\pm$0.04} \\
Autograd, $\lambda=10^{-2}$ & 17.15{\scriptsize$\pm$0.01} & 17.05{\scriptsize$\pm$0.01} & 17.14{\scriptsize$\pm$0.02} & 17.04{\scriptsize$\pm$0.01} & 18.91{\scriptsize$\pm$0.13} & 18.91{\scriptsize$\pm$0.13} & 17.16{\scriptsize$\pm$0.02} & 17.05{\scriptsize$\pm$0.00} \\
Fixed small $\sigma$ & 22.75{\scriptsize$\pm$0.03} & \textbf{22.75}{\scriptsize$\pm$0.03} & 21.61{\scriptsize$\pm$0.07} & \textbf{21.66}{\scriptsize$\pm$0.04} & 21.40{\scriptsize$\pm$0.09} & \textbf{21.38}{\scriptsize$\pm$0.09} & 24.50{\scriptsize$\pm$0.02} & 24.50{\scriptsize$\pm$0.02} \\
ALPS & 22.88{\scriptsize$\pm$0.04} & \underline{22.73}{\scriptsize$\pm$0.04}$^{\dag}$ & \underline{22.38}{\scriptsize$\pm$0.07}$^{\dag}$ & \underline{21.64}{\scriptsize$\pm$0.04}$^{\dag}$ & \underline{21.75}{\scriptsize$\pm$0.06} & \underline{21.36}{\scriptsize$\pm$0.08}$^{\dag}$ & 24.52{\scriptsize$\pm$0.02} & 24.52{\scriptsize$\pm$0.02} \\
\bottomrule
\end{tabular*}
{}
\caption{PSNR (dB) against the clean parrot image at $4\times$, of the best
epoch (highest $1\times$ PSNR; for the unregularized network, oracle early
stopping) and of the final epoch; mean $\pm$ standard deviation over 10
seeds. Bold: best; underlined: second best; $^\dag$: not significantly
different from the best (repeated-measures ANOVA, Tukey HSD, $p\ge0.05$).
The full tables for all images and resolutions are in Tables~\ref{tab:x1}--\ref{tab:x4}
(Appendix~D).}
\label{tab:main}
\end{table*}

\section{Experiments}
We train SIRENs~\citep{sitzmann2020siren} on three images: the grayscale
cameraman ($128\times128$) and the color parrot and
butterfly~\citep{saragadam2023wire} ($128\times85$), each a high-resolution
original downsampled by 4. Each is fit under Gaussian label noise, Poisson
label noise, coordinate jitter, and no noise, and scored by the Peak Signal-to-Noise Ratio (PSNR) against the
clean image at $1\times$, $2\times$, and $4\times$ (Appendix~C).

\paragraph{Baselines.}
We compare ALPS ($\lambda=10^{-4}$, $M=16$) with (a) the unregularized
network; (b) the autograd $H^1$
penalty~\citep{drucker1992double,varga2018gradientreg}, the mean of
$\|\nabla_xf\|^2$ over a uniform batch of $5\%$ of the training pixels, at
$\lambda\in\{10^{-4},10^{-3},10^{-2}\}$; and (c) \emph{fixed small $\sigma$},
the ALPS penalty with $\sigma$ held at its final value from the first step,
which isolates the annealing. All runs share the optimizer and 8000
full-batch gradient steps, one per epoch. We score the final epoch and the best epoch (highest
$1\times$ PSNR) to represent oracle early stopping.
Each setting is run with 10 seeds, each fixing the initialization and the
noise draw; we compare methods by a repeated-measures ANOVA over seeds
followed by Tukey's HSD.

\paragraph{Results.}
Table~\ref{tab:main} gives the PSNR values for the parrot image at $4\times$ under the jitter and Poisson noise conditions; the full results are available in Table~\ref{tab:x4}. Under each kind of noise, the unregularized network peaks
early and then fits the noise, losing 3.6--6.1\,dB between its best and final
epochs. ALPS behaves like the unregularized network in early training and then tends toward the behavior of
small $\sigma$. Its best epoch is within 0.03--0.58\,dB of the oracle
peak, and not significantly below it under Poisson noise on the parrot and
the butterfly. Its final epoch is within 0.06\,dB of fixed small
$\sigma$ and never significantly different. The best epoch under ALPS is up to
0.8\,dB above that of fixed small $\sigma$. The final epoch of ALPS is
3.3--5.4\,dB above the unregularized network and 0.1--1.1\,dB above the
autograd penalty at its best strength for each condition. Figure~\ref{fig:fits}
shows the fits; their gradients and Laplacians are in Appendix~D.

\begin{figure*}[tb]
\centering
\includegraphics[width=0.95\textwidth]{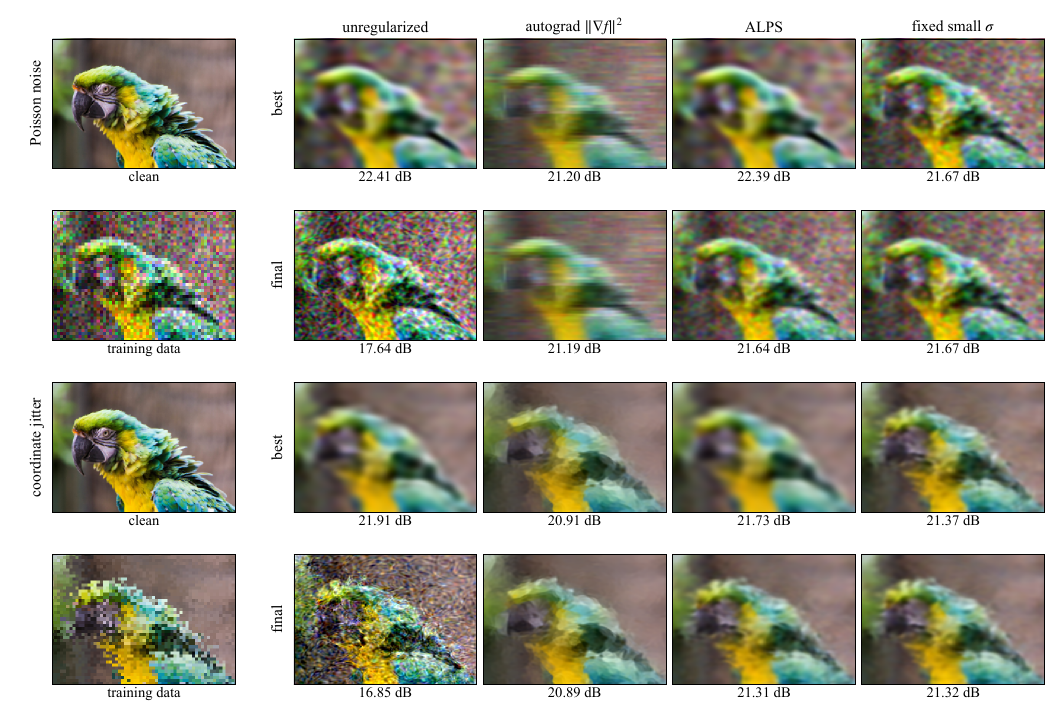}
\caption{Best (upper row of each pair) and final (lower row) fits at
$4\times$ for each method of Figure~\ref{fig:curves}, under Poisson
noise (top) and coordinate jitter (bottom); crop of the parrot's head, each
labeled with its PSNR over the whole $4\times$ image. The left column shows
the clean image and the training data.}
\label{fig:fits}
\end{figure*}

\section{Discussion and Conclusion}
ALPS largely removes the need to stop early: its final epoch is within
0.3--0.8\,dB at $4\times$ of the oracle-stopped unregularized network. Annealing allows for a stronger early fit for compatibility with early stopping at no
cost to the final fit. 

\paragraph{Limitations.}
Regularization has a price on noise-free data: at the $\lambda$ that suits
noisy data, ALPS finishes 2.6--3.0\,dB below the unregularized network at
$4\times$. A first-order Sobolev penalty also smooths edges, unlike total
variation~\citep{chartrand2011noisysobolev}. We used one $\lambda$, did not
quantify clusters that leave $\Omega$, and did not benchmark time or memory.
Theorem~\ref{thm:alps} needs $f\in C^1$, which excludes ReLU networks. The
experiments are of limited scope, covering one architecture and three images. We also only evaluate one instantiation of ALPS using a uniform distribution to draw anchors and an isotropic Gaussian to sample neighborhoods.

\paragraph{Conclusion.}
ALPS estimates the $\Sigma$-weighted Dirichlet energy of a network from forward evaluations at
unlabeled coordinates, with a size that shrinks during training. Our theory
shows that the estimate is consistent for any cluster law with finite second
moment, which invites laws richer than the isotropic Gaussian we tested: a
cluster covariance that depends on the anchor, narrow across edges and wide
along them, would make ALPS a counterpart of anisotropic
diffusion~\citep{perona1990scale}. Our experiments are a proof of concept: on
noisy images, ALPS keeps a SIREN from fitting the noise and ends within a
fraction of a decibel of an oracle-stopped fit.

\bibliography{alps}

\appendix

\section{Appendix A: Proof of Theorem 1}
Throughout, $f\colon\mathbb{R}^d\to\mathbb{R}$ is real-valued (vector outputs:
Corollary~\ref{cor:gauss}), $\|\cdot\|$ is the Euclidean norm, $X'$ is an
independent copy of a random vector $X$, and $\mathrm{sd}(U)=(\Var U)^{1/2}$.

\subsection{A.1 The notions}

\paragraph{The cluster.}
The cluster at anchor $a$ with scale $\sigma>0$ is $X=a+\sigma Z$, with $Z$
as in Theorem~\ref{thm:alps}; variances over the cluster are taken under the
law of $Z$. Since $X-\mathbb{E}X=\sigma(Z-\mathbb{E}Z)$, $\Cov X=\sigma^2\Sigma$,
and for fixed $u\in\mathbb{R}^d$
\begin{equation}\label{eq:linvar}
\Var(u\cdot X)=u^\top\Cov(X)\,u=\sigma^2u^\top\Sigma u .
\end{equation}

\paragraph{The tangent plane.}
On the cluster, $T_a(x)=f(a)+\nabla f(a)\cdot(x-a)$ equals
$f(a)+\sigma\nabla f(a)\cdot Z$, so by \eqref{eq:linvar}
$\Var T_a(X)=\sigma^2\nabla f(a)^\top\Sigma\nabla f(a)$, the target of the theorem.

\paragraph{The oscillation of $\nabla f$.}
For $a\in\mathbb{R}^d$, a set $K$ and $\delta\ge0$, let
\[
\omega_a(\delta)=\sup_{\|y-a\|\le\delta}\|\nabla f(y)-\nabla f(a)\|,
\]
and $\omega_K(\delta)=\sup_{a\in K}\omega_a(\delta)$.
Both are nondecreasing in $\delta$. With $L=\sup_{\mathbb{R}^d}\|\nabla f\|$
as in Theorem~\ref{thm:alps}, the triangle inequality gives
$\|\nabla f(y)-\nabla f(a)\|\le\|\nabla f(y)\|+\|\nabla f(a)\|\le2L$, so
$\omega_K\le2L$.

\subsection{A.2 Nearly equal variables have nearly equal variances}

\begin{lemma}\label{lem:seminorm}
Let $W$ and $U$ be real random variables with finite second moments, possibly
correlated, and let $V=U-W$ and $\eta=\mathrm{sd}\,V$. Then
(a) $|\mathrm{sd}\,U-\mathrm{sd}\,W|\le\eta$, and
(b) $|\Var U-\Var W|\le2\eta\,\mathrm{sd}\,W+\eta^2$.
\end{lemma}

\begin{proof}
Write $\|A\|_2=(\mathbb{E}A^2)^{1/2}$, the norm of the inner product
$\langle A,B\rangle=\mathbb{E}[AB]$ on random variables with finite second
moment, and $\bar A=A-\mathbb{E}A$, so that $\mathrm{sd}\,A=\|\bar A\|_2$ and
$\Cov(A,B)=\langle\bar A,\bar B\rangle$.
(a) Since $\bar U=\bar W+\bar V$, Minkowski's inequality gives
$\mathrm{sd}\,U=\|\bar W+\bar V\|_2\le\|\bar W\|_2+\|\bar V\|_2=\mathrm{sd}\,W+\eta$.
Since $\bar W=\bar U-\bar V$, likewise
$\mathrm{sd}\,W\le\mathrm{sd}\,U+\eta$. The two inequalities together are (a).
(b) Expanding the square,
\[
\begin{split}
\Var U&=\|\bar W+\bar V\|_2^2=\|\bar W\|_2^2+2\langle\bar W,\bar V\rangle+\|\bar V\|_2^2\\
&=\Var W+2\Cov(W,V)+\eta^2 .
\end{split}
\]
The Cauchy--Schwarz inequality for this inner product gives
$|\Cov(W,V)|=|\langle\bar W,\bar V\rangle|\le\|\bar W\|_2\|\bar V\|_2=\eta\,\mathrm{sd}\,W$.
Hence
$|\Var U-\Var W|=|2\Cov(W,V)+\eta^2|\le2|\Cov(W,V)|+\eta^2\le2\eta\,\mathrm{sd}\,W+\eta^2$.
\end{proof}

\subsection{A.3 Proof of Theorem 1}

\begin{proof}[Proof of Theorem~\ref{thm:alps}]
\emph{The modulus vanishes.} Let $K_1=\{z:\mathrm{dist}(z,K)\le1\}$, a compact
set, on which $\nabla f$ is uniformly continuous. If $\delta\le1$, $a\in K$ and
$\|y-a\|\le\delta$, then $a,y\in K_1$ and $\|y-a\|\le\delta$, so
$\omega_K(\delta)\le\sup\{\|\nabla f(y)-\nabla f(x)\|:x,y\in K_1,\ \|y-x\|\le\delta\}$,
which tends to $0$ as $\delta\to0$ by uniform continuity.

\emph{The tangent-plane remainder.} Fix $a\in K$ and put $g=\nabla f(a)$. Define
the rescaled increment, its tangent-plane part and the remainder by
\[
Y=\frac{f(a+\sigma Z)-f(a)}{\sigma},\qquad G=g\cdot Z,\qquad R=Y-G .
\]
By the fundamental theorem of calculus along the segment $t\mapsto a+t\sigma Z$,
$t\in[0,1]$,
\[
f(a+\sigma Z)-f(a)=\int_0^1\nabla f(a+t\sigma Z)\cdot\sigma Z\,dt ,
\]
so dividing by $\sigma$ and subtracting $G=\int_0^1g\cdot Z\,dt$,
\[
R=\int_0^1\big(\nabla f(a+t\sigma Z)-g\big)\cdot Z\,dt .
\]
For $t\in[0,1]$, $\|(a+t\sigma Z)-a\|=t\sigma\|Z\|\le\sigma\|Z\|$, so by the definition of $\omega_a$ and $\omega_K$
$\|\nabla f(a+t\sigma Z)-g\|\le\omega_a(\sigma\|Z\|)\le\omega_K(\sigma\|Z\|)$.
By the Cauchy--Schwarz inequality in $\mathbb{R}^d$ under the integral,
\begin{equation}\label{eq:rem}
|R|\le\int_0^1\|\nabla f(a+t\sigma Z)-g\|\,\|Z\|\,dt\le\omega_K(\sigma\|Z\|)\,\|Z\| .
\end{equation}
The right side does not depend on $a\in K$. Let
$\varepsilon(\sigma)^2=\mathbb{E}\big[\omega_K(\sigma\|Z\|)^2\|Z\|^2\big]$; the
integrand is measurable because $\omega_K$ is nondecreasing. Since
$\mathbb{E}\|Z\|^2<\infty$, $\|Z\|<\infty$ almost surely, so $\sigma\|Z\|\to0$
and $\omega_K(\sigma\|Z\|)\to0$ almost surely as $\sigma\to0$. The integrand is
at most $(2L)^2\|Z\|^2$ (since $\omega_K\le2L$), which has finite mean $4L^2\,\mathbb{E}\|Z\|^2$;
so $\varepsilon(\sigma)\to0$ by dominated convergence.

\emph{(i).} For any random variable $V$,
$\Var V=\mathbb{E}V^2-(\mathbb{E}V)^2\le\mathbb{E}V^2$. Applying this to $V=R$,
then squaring \eqref{eq:rem} and taking expectations,
\[
\eta^2:=\Var R\le\mathbb{E}R^2\le\mathbb{E}\big[\omega_K(\sigma\|Z\|)^2\|Z\|^2\big]=\varepsilon(\sigma)^2 ,
\]
so $\eta\le\varepsilon(\sigma)$. For the two main terms: subtracting the
constant $f(a)$ does not change the variance, and dividing by $\sigma$ divides
it by $\sigma^2$, so
\[
\Var Y=\frac{\Var\big(f(a+\sigma Z)-f(a)\big)}{\sigma^2}=\frac{\Var f(a+\sigma Z)}{\sigma^2};
\]
and \eqref{eq:linvar} with $a=0$, $\sigma=1$ (so $X=Z$) and $u=g$ gives
$\Var G=g^\top\Sigma g$. Since $\Sigma$ is positive semidefinite, its largest
eigenvalue is at most the sum of its eigenvalues, $\tr\Sigma$, so
\[
\Var G=g^\top\Sigma g\le\tr\Sigma\,\|g\|^2\le L^2\tr\Sigma ,
\]
so $\mathrm{sd}\,G\le L\sqrt{\tr\Sigma}$.
$G$ and $R$ have finite second moments
($\mathbb{E}G^2\le\|g\|^2\mathbb{E}\|Z\|^2$ by Cauchy--Schwarz, and
$|R|\le2L\|Z\|$ by \eqref{eq:rem} and $\omega_K\le2L$), hence so does $Y=G+R$.
Lemma~\ref{lem:seminorm}(b) with $U=Y$, $W=G$ and $V=U-W=R$ then gives, with
$\varepsilon=\varepsilon(\sigma)$,
\[
\begin{split}
\Big|\frac{\Var f(a+\sigma Z)}{\sigma^2}-g^\top\Sigma g\Big|
&=|\Var Y-\Var G|\\
&\le2\eta\,\mathrm{sd}\,G+\eta^2\\
&\le2\varepsilon\,L\sqrt{\tr\Sigma}+\varepsilon^2\\
&=\varepsilon\big(2L\sqrt{\tr\Sigma}+\varepsilon\big).
\end{split}
\]
The right side does not depend on $a\in K$ and tends to $0$, which is (i).

\emph{(ii).} For $x,y\in\mathbb{R}^d$, the fundamental theorem of calculus
along the segment from $y$ to $x$ and the Cauchy--Schwarz inequality give
\[
\begin{split}
|f(x)-f(y)|&=\Big|\int_0^1\nabla f(y+t(x-y))\cdot(x-y)\,dt\Big|\\
&\le L\|x-y\| ,
\end{split}
\]
so, with $Y_a=\big(f(a+\sigma Z)-f(a)\big)/\sigma$ for each anchor $a$ and
$\sigma>0$ fixed, $|Y_a|\le L\sigma\|Z\|/\sigma=L\|Z\|$. For each value of
$Z$, $a\mapsto Y_a$ is continuous because $f$ is, and $|Y_a|\le L\|Z\|$,
$Y_a^2\le L^2\|Z\|^2$ with $\mathbb{E}\|Z\|^2<\infty$; so by dominated
convergence $a\mapsto\mathbb{E}Y_a$ and $a\mapsto\mathbb{E}Y_a^2$ are
continuous, and hence so is
$a\mapsto\Var f(a+\sigma Z)/\sigma^2=\Var Y_a=\mathbb{E}Y_a^2-(\mathbb{E}Y_a)^2$
(the first equality as in (i)). In particular the integral in (ii) is defined.
Moreover, at every $a$,
\begin{equation}\label{eq:lipbound}
\frac{\Var f(a+\sigma Z)}{\sigma^2}=\Var Y_a\le\mathbb{E}Y_a^2
\le L^2\,\mathbb{E}\|Z\|^2 ,
\end{equation}
a constant, and by (i) with $K=\{a\}$ the left side converges at every $a$ to
$\nabla f(a)^\top\Sigma\nabla f(a)$. Since $\rho$ is a probability measure,
bounded convergence gives (ii).
\end{proof}

\section{Appendix B: The Multi-Anchor Estimator}
At fixed $\sigma$, draw $M$ anchors $a_1,\dots,a_M$ i.i.d.\ from $\rho$, and at
each anchor $n\ge2$ points $X_{ij}=a_i+\sigma Z_{ij}$, $j\le n$, with the
$Z_{ij}$ i.i.d.\ copies of $Z$ independent of the anchors; $B=Mn$. Let
$s_i^2=\frac1{n-1}\sum_j(f(X_{ij})-\bar f_i)^2$, with $\bar f_i$ the mean of $f$
over cluster $i$, and $P=\frac1M\sum_is_i^2$ (so $\widehat P_\sigma=P/(\sigma^2\tau)$
in Algorithm~\ref{alg:alps}). Write $v(a)=\Var f(a+\sigma Z)$ and
$\mu_4(a)=\mathbb{E}\big(f(a+\sigma Z)-\mathbb{E}f(a+\sigma Z)\big)^4$.

\begin{proposition}\label{prop:estimator}
Let $f$ be as in Theorem~\ref{thm:alps}, $\mathbb{E}\|Z\|^4<\infty$, and $\rho$
a Borel probability measure. For every $\sigma>0$, $M\ge1$ and $n\ge2$:
(a) $\mathbb{E}P=\int v\,d\rho$;
(b) $\Var P=\frac{\Var_\rho v}{M}+\frac1B\int\big(\mu_4-\frac{n-3}{n-1}v^2\big)\,d\rho$;
(c) replacing $s_i^2$ by the biased variance $\frac{n-1}n s_i^2$ multiplies the
mean in (a) by $1-\frac MB$ and the variance in (b) by $(1-\frac MB)^2$.
\end{proposition}

\begin{proof}
First, $\mu_4$ is finite. Let $Y=f(a+\sigma Z)$ and $Y'=f(a+\sigma Z')$. Since
$\mathbb{E}[Y-Y'\mid Y]=Y-\mathbb{E}Y$ and $t\mapsto t^4$ is convex, Jensen's
inequality gives $(Y-\mathbb{E}Y)^4\le\mathbb{E}[(Y-Y')^4\mid Y]$; taking
expectations and using $|Y-Y'|\le L\sigma\|Z-Z'\|$,
$\mu_4(a)\le\mathbb{E}(Y-Y')^4\le L^4\sigma^4\,\mathbb{E}\|Z-Z'\|^4<\infty$.

Given $a_i$, the $f(X_{ij})$ are i.i.d.\ with variance $v(a_i)$ and central
fourth moment $\mu_4(a_i)$, so the sample variance satisfies~\citep[Ex.~5.8]{casella2002statistical}
$\mathbb{E}[s_i^2\mid a_i]=v(a_i)$ and
\[
\Var(s_i^2\mid a_i)=\frac1n\Big(\mu_4(a_i)-\frac{n-3}{n-1}v(a_i)^2\Big).
\]
The $s_i^2$ are i.i.d.\ over $i$, so $\mathbb{E}P=\mathbb{E}s_1^2$ and
$\Var P=\Var(s_1^2)/M$. By the tower property,
$\mathbb{E}s_1^2=\mathbb{E}\,\mathbb{E}[s_1^2\mid a_1]=\int v\,d\rho$, which is
(a). By the law of total variance,
\[
\begin{split}
\Var s_1^2&=\Var\mathbb{E}[s_1^2\mid a_1]+\mathbb{E}\Var(s_1^2\mid a_1)\\
&=\Var_\rho v+\frac1n\int\Big(\mu_4-\frac{n-3}{n-1}v^2\Big)\,d\rho ,
\end{split}
\]
and dividing by $M$, with $Mn=B$, gives (b). For (c),
$\frac{n-1}n=1-\frac1n=1-\frac MB$ is a constant $c$, and
$\mathbb{E}[cP]=c\,\mathbb{E}P$, $\Var(cP)=c^2\Var P$.
\end{proof}

\paragraph{The split at fixed $B$.} Multiplying (b) by $B=Mn$ and writing
$\frac{n-3}{n-1}=1-\frac2{n-1}$,
\[
B\Var P=n\Var_\rho v+\int(\mu_4-v^2)\,d\rho+\frac2{n-1}\int v^2\,d\rho .
\]
The first term grows with $n$ and the last shrinks. Setting the derivative in
$n$ to zero, $\Var_\rho v-\frac{2}{(n-1)^2}\int v^2d\rho=0$, gives the
minimizer over real $n$, $n-1=\big(2\int v^2d\rho/\Var_\rho v\big)^{1/2}$. A single anchor ($M=1$)
has $\Var P\ge\Var_\rho v$ however large $B$ is, while $M\propto B$ gives
$\Var P=O(1/B)$.

\section{Appendix C: Experiment Settings}\label{app:exp}
All settings are in the configuration files of the code release.

\paragraph{Data.} The high-resolution (HR) originals are the cameraman of
\texttt{scikit-image} v0.24.0 ($512\times512$, grayscale, replicated to three
channels) and the parrot and butterfly of \citet{saragadam2023wire}, resized to
$512\times340$. The training image is the HR image downsampled by 4 with area
averaging ($128\times128$ or $128\times85$); the $2\times$ reference is the HR
image downsampled by 2, and the $4\times$ reference is the HR image. The code's
domain is $\Omega=[-1,1]^2$, not $[0,1]^2$, which only rescales $\sigma$ and
$\lambda$. The horizontal pixel spacing of the training image is $h=2/127$.

\paragraph{Noise.} Each seed perturbs the training data once, before training. \emph{Gaussian:} pixel values in
$[0,1]$ plus $N(0,0.1^2)$. \emph{Poisson:} as in \citet{saragadam2023wire},
$y\mapsto\big(\mathrm{Poisson}(30y)+N(0,2^2)\big)/30$.
\emph{Jitter:} the training coordinates plus $N(0,0.02^2)$ on each axis
($1.27h$ horizontally), with the pixel values unchanged. \emph{Noise-free:} no
perturbation.

\paragraph{Model and optimizer.} SIREN with 3 sine layers of width 256 and a
linear output layer, $\omega=30$ in every sine layer; first-layer weights
$U(-1/\mathrm{fan_{in}},1/\mathrm{fan_{in}})$, later weights
$U(-\sqrt{6/\mathrm{fan_{in}}}/\omega,\sqrt{6/\mathrm{fan_{in}}}/\omega)$, and
each bias drawn from its weight's range. The loss is the MSE over all training
pixels; one full-batch Adam step per epoch, 8000 steps, learning rate $10^{-4}$ after a linear warmup over the first 400 steps,
then cosine decay to 0 at the last step.

\paragraph{Penalties.} \emph{Autograd:}
$\frac1C\sum_c\frac1B\sum_x\|\nabla_xf_c(x)\|^2$ by autograd on $B$ training
coordinates drawn uniformly each step,
$B=5\%$ of the training pixels (544 for the parrot and butterfly, 819 for the
cameraman), $\lambda\in\{10^{-4},10^{-3},10^{-2}\}$. \emph{ALPS:}
Algorithm~\ref{alg:alps} with the same $B$ (816 for the cameraman), $M=16$ anchors drawn uniformly on
$\Omega$, $n=34$ (parrot, butterfly) or $51$ (cameraman) points per anchor,
$\lambda=10^{-4}$. The code uses the biased variance, so by
Proposition~\ref{prop:estimator}(c) its penalty is $1-\frac1n$ times
$\widehat P_\sigma$ ($0.97$ or $0.98$), a factor $\lambda$ absorbs. Cluster
points are not clipped to $\Omega$. Annealed: $\sigma_0=1$ ($63.5h$),
$\sigma_T=10^{-5}$ ($6.4\times10^{-4}h$), cosine in $\log\sigma$ over the first
$T_a=1000$ steps (with $t/(T_a-1)$ in place of $t/T_a$), then held
(Figure~\ref{fig:draws}). Fixed small $\sigma$: $\sigma=10^{-5}$ throughout.

\paragraph{Evaluation.} PSNR against the clean image at $1\times$ after every
step, and at $2\times$ and $4\times$ every 100 steps and after the last. The
best epoch maximizes the $1\times$ PSNR; its $2\times$ and $4\times$ PSNR use
the same weights. A seed fixes the initialization, the noise draw and the
penalty batches. In all, 720 runs (3 images, 4 conditions, 6 settings, 10
seeds), each on one CPU thread.

\section{Appendix D: Additional Results}
\begin{figure*}[p]
\centering
\includegraphics[width=0.95\textwidth]{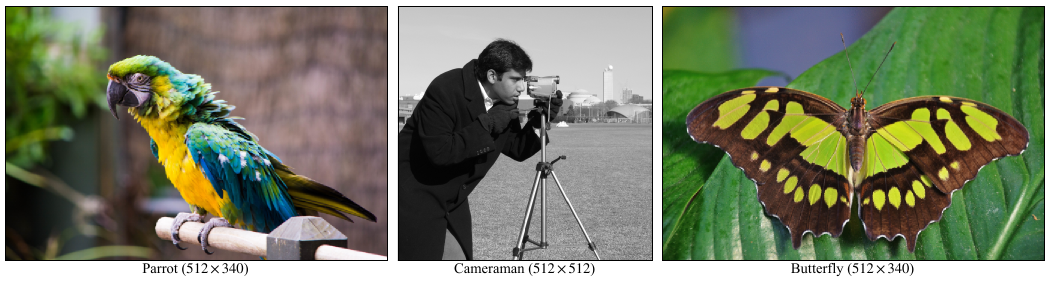}
\caption{The three clean high-resolution originals, which are the
$4\times$ references; the training images are these downsampled by 4 with
area averaging (Appendix~C).}
\label{fig:app-clean}
\end{figure*}

\begin{figure*}[p]
\centering
\includegraphics[width=0.95\textwidth]{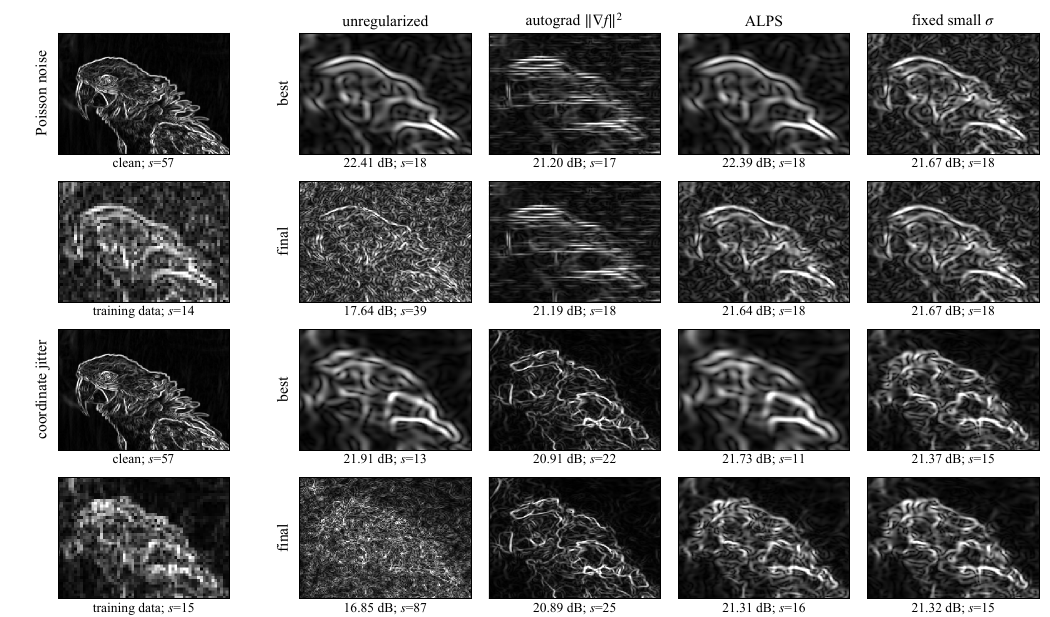}
\caption{Gradient magnitude $\|\nabla g\|$ of the grey level
$g=\frac1C\sum_cf_c$ of the fits of Figure~\ref{fig:fits} (parrot, $4\times$,
seed 0, same crop and layout). The fits' gradients are analytic; those of the
clean image and the training data are finite differences. Each panel has its
own scale $s$ (the 99.5th percentile of the panel), printed under it with the
PSNR of the whole $4\times$ image; white is $s$.}
\label{fig:app-parrot-grad}
\end{figure*}

\begin{figure*}[p]
\centering
\includegraphics[width=0.95\textwidth]{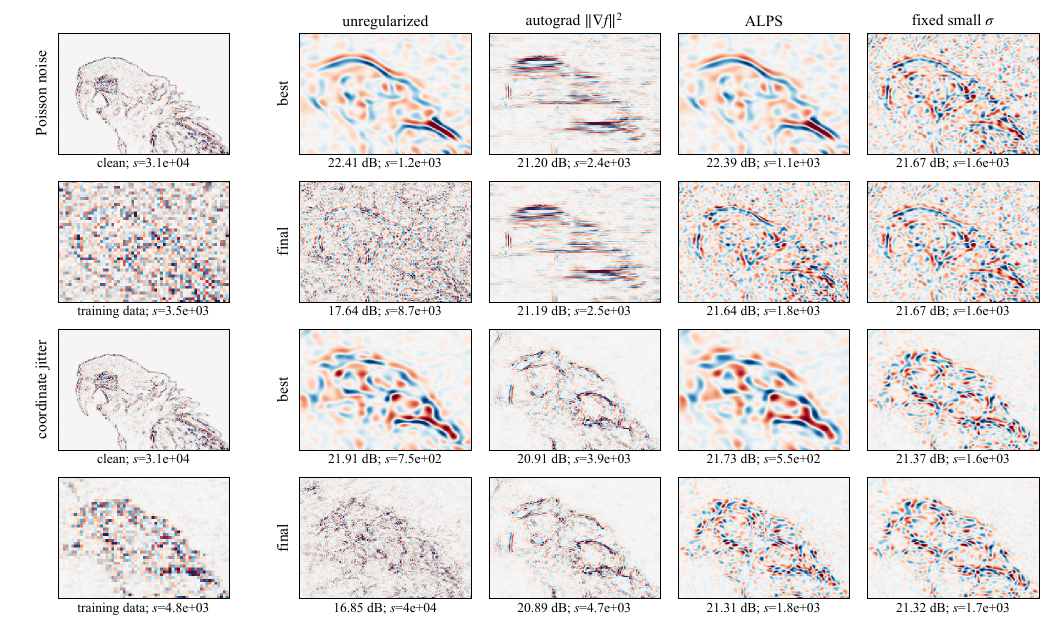}
\caption{Laplacian $\Delta g$ of the grey level of the fits of
Figure~\ref{fig:fits}, as in Figure~\ref{fig:app-parrot-grad}; blue is
$-s$ and red is $+s$.}
\label{fig:app-parrot-lap}
\end{figure*}

\begin{figure*}[p]
\centering
\includegraphics[width=0.95\textwidth]{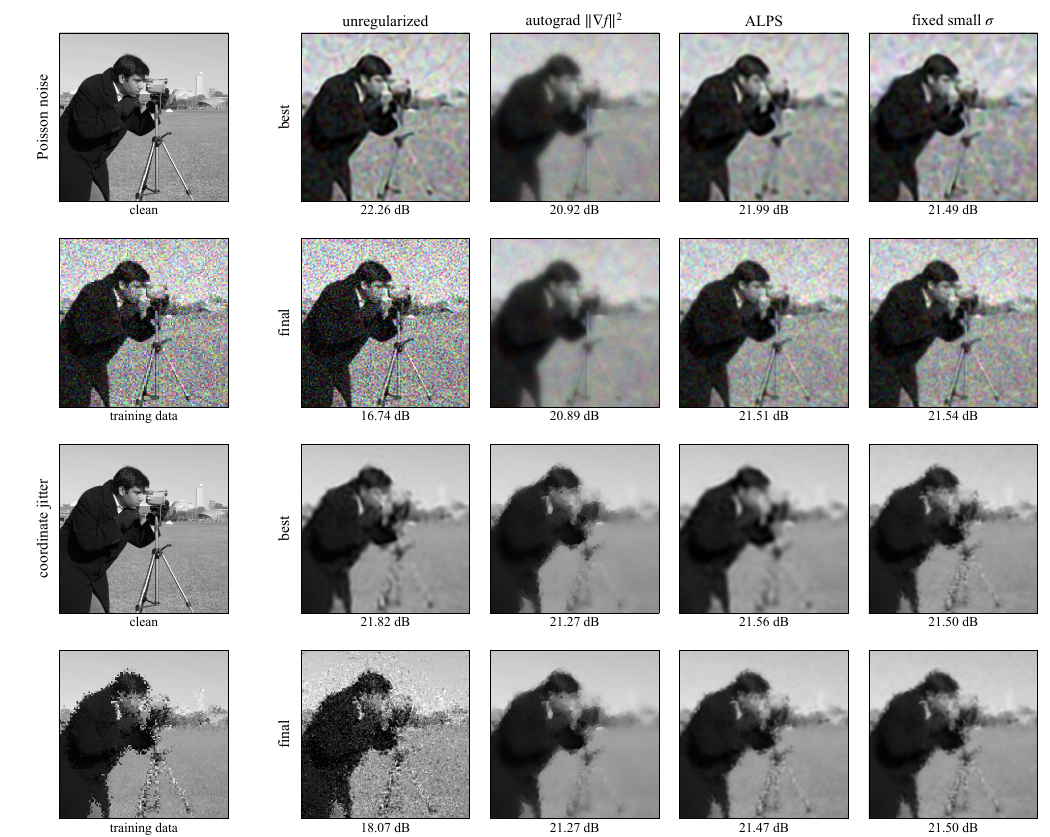}
\caption{Best and final fits of the cameraman at $4\times$,
seed 0, as in Figure~\ref{fig:fits} but for the whole image.}
\label{fig:app-cameraman-fit}
\end{figure*}

\begin{figure*}[p]
\centering
\includegraphics[width=0.95\textwidth]{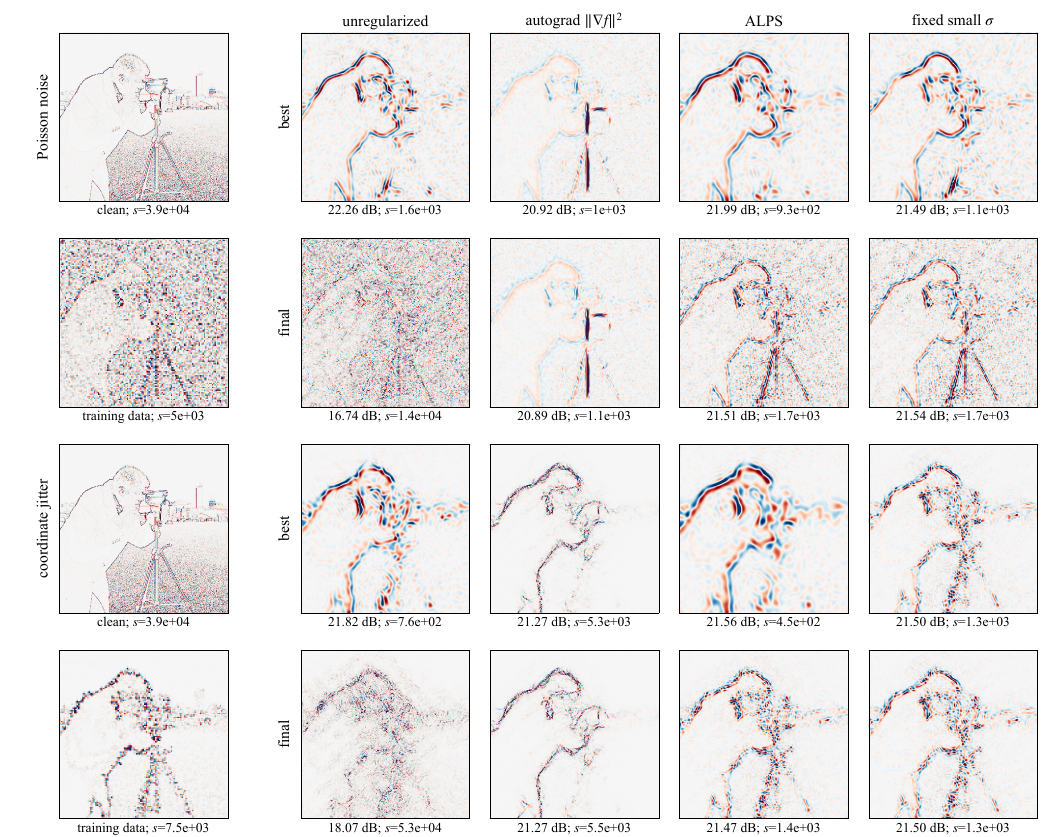}
\caption{Laplacian of the grey level of the cameraman fits
of Figure~\ref{fig:app-cameraman-fit}, as in
Figure~\ref{fig:app-parrot-lap}.}
\label{fig:app-cameraman-lap}
\end{figure*}

\begin{figure*}[p]
\centering
\includegraphics[width=0.95\textwidth]{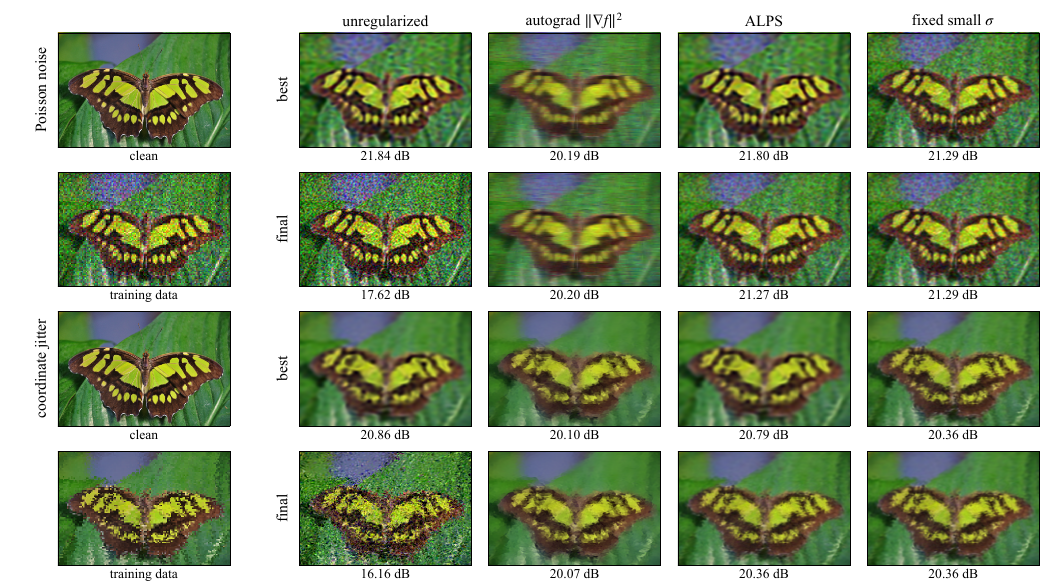}
\caption{Best and final fits of the butterfly at $4\times$,
seed 0, as in Figure~\ref{fig:app-cameraman-fit}.}
\label{fig:app-butterfly-fit}
\end{figure*}

\begin{figure*}[p]
\centering
\includegraphics[width=0.95\textwidth]{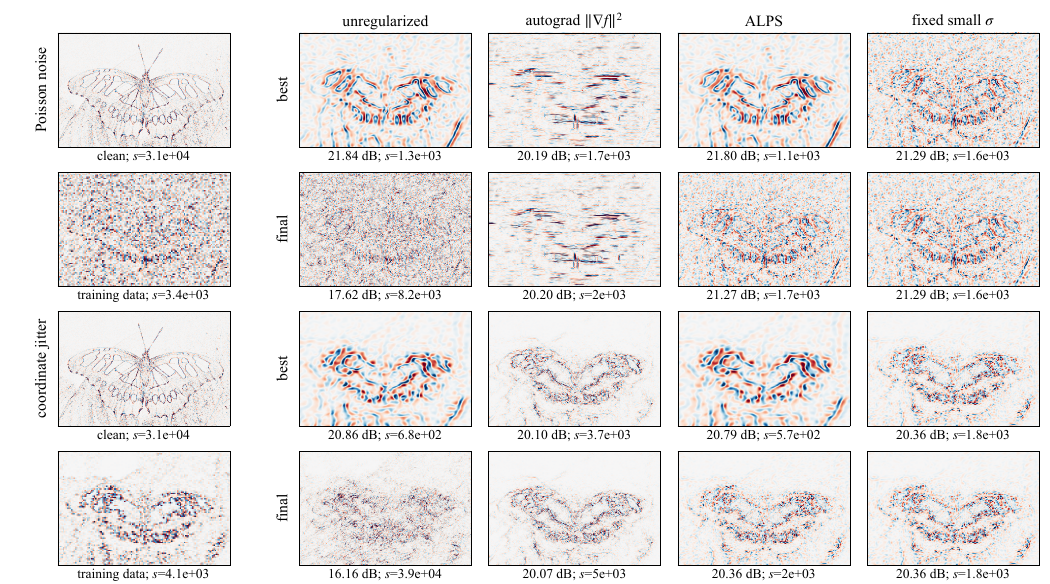}
\caption{Laplacian of the grey level of the butterfly fits
of Figure~\ref{fig:app-butterfly-fit}, as in
Figure~\ref{fig:app-parrot-lap}.}
\label{fig:app-butterfly-lap}
\end{figure*}

Figure~\ref{fig:app-clean} shows the clean images. Tables~\ref{tab:x1}--\ref{tab:x4}
give the PSNR of every method at each resolution; every repeated-measures ANOVA rejects equal means
($p<10^{-50}$). Figures~\ref{fig:app-parrot-grad} and~\ref{fig:app-parrot-lap}
show the gradient magnitude and Laplacian of the parrot fits of
Figure~\ref{fig:fits}: the unregularized final Laplacian is noise-dominated,
autograd ($\lambda=10^{-3}$) flattens all but strong edges, and ALPS keeps the
contours over a small noise floor.
Figures~\ref{fig:app-cameraman-fit}--\ref{fig:app-butterfly-lap} show the
other images.

\begin{table*}[p]
\centering
\footnotesize
\setlength{\tabcolsep}{3.5pt}
\begin{tabular}{lllrrrrrr}
\toprule
Image & Condition & Iterate & Unreg. & AG $10^{-4}$ & AG $10^{-3}$ & AG $10^{-2}$ & Fixed $\sigma$ & ALPS \\
\midrule
Parrot & Gaussian & best & \textbf{25.88}$\pm$0.07\phantom{$^{***}$} & \underline{25.68}$\pm$0.05$^{***}$ & 23.19$\pm$0.11$^{***}$ & 17.87$\pm$0.02$^{***}$ & 25.18$\pm$0.06$^{***}$ & 25.54$\pm$0.06$^{***}$ \\
 &  & final & 20.01$\pm$0.03\phantom{$^{***}$} & 21.50$\pm$0.11$^{***}$ & 23.17$\pm$0.12$^{***}$ & 17.74$\pm$0.01$^{***}$ & \textbf{25.18}$\pm$0.06$^{***}$ & \underline{25.10}$\pm$0.07$^{***\dag}$ \\
\cmidrule(l){2-9}
 & Poisson & best & \textbf{24.69}$\pm$0.11\phantom{$^{***}$} & 24.65$\pm$0.10$^{\dag}$ & 23.02$\pm$0.08$^{***}$ & 17.85$\pm$0.02$^{***}$ & 23.36$\pm$0.12$^{***}$ & \underline{24.67}$\pm$0.11$^{\dag}$ \\
 &  & final & 17.64$\pm$0.04\phantom{$^{***}$} & 18.69$\pm$0.06$^{***}$ & 22.97$\pm$0.09$^{***}$ & 17.73$\pm$0.01$^{**}$ & \textbf{23.29}$\pm$0.07$^{***}$ & \underline{23.22}$\pm$0.06$^{***}$ \\
\cmidrule(l){2-9}
 & Jitter & best & \textbf{24.12}$\pm$0.10\phantom{$^{***}$} & 23.80$\pm$0.10$^{***}$ & 22.73$\pm$0.08$^{***}$ & 19.99$\pm$0.16$^{***}$ & 23.35$\pm$0.12$^{***}$ & \underline{23.91}$\pm$0.08$^{***}$ \\
 &  & final & 16.97$\pm$0.22\phantom{$^{***}$} & 22.14$\pm$0.12$^{***}$ & 22.70$\pm$0.08$^{***}$ & 19.99$\pm$0.16$^{***}$ & \textbf{23.33}$\pm$0.13$^{***}$ & \underline{23.30}$\pm$0.11$^{***\dag}$ \\
\cmidrule(l){2-9}
 & Noise-free & best & \textbf{57.92}$\pm$0.40\phantom{$^{***}$} & \underline{37.31}$\pm$0.19$^{***}$ & 23.24$\pm$0.06$^{***}$ & 17.88$\pm$0.02$^{***}$ & 29.12$\pm$0.07$^{***}$ & 29.19$\pm$0.06$^{***}$ \\
 &  & final & \textbf{57.92}$\pm$0.40\phantom{$^{***}$} & \underline{37.31}$\pm$0.19$^{***}$ & 23.20$\pm$0.06$^{***}$ & 17.75$\pm$0.00$^{***}$ & 29.12$\pm$0.07$^{***}$ & 29.19$\pm$0.06$^{***}$ \\
\midrule
Cameraman & Gaussian & best & \textbf{26.48}$\pm$0.11\phantom{$^{***}$} & \underline{25.92}$\pm$0.06$^{***}$ & 23.05$\pm$0.06$^{***}$ & 19.21$\pm$0.06$^{***}$ & 25.75$\pm$0.05$^{***}$ & 25.64$\pm$0.06$^{***}$ \\
 &  & final & 20.01$\pm$0.02\phantom{$^{***}$} & 24.18$\pm$0.09$^{***}$ & 23.00$\pm$0.06$^{***}$ & 18.97$\pm$0.01$^{***}$ & \textbf{25.75}$\pm$0.05$^{***}$ & \underline{25.64}$\pm$0.06$^{***}$ \\
\cmidrule(l){2-9}
 & Poisson & best & \textbf{24.80}$\pm$0.09\phantom{$^{***}$} & \underline{24.63}$\pm$0.07$^{***}$ & 22.86$\pm$0.03$^{***}$ & 19.20$\pm$0.05$^{***}$ & 23.69$\pm$0.09$^{***}$ & 24.51$\pm$0.04$^{***}$ \\
 &  & final & 16.72$\pm$0.03\phantom{$^{***}$} & 19.80$\pm$0.12$^{***}$ & 22.81$\pm$0.04$^{***}$ & 18.96$\pm$0.02$^{***}$ & \textbf{23.64}$\pm$0.05$^{***}$ & \underline{23.55}$\pm$0.03$^{***}$ \\
\cmidrule(l){2-9}
 & Jitter & best & \textbf{24.12}$\pm$0.12\phantom{$^{***}$} & \underline{23.86}$\pm$0.10$^{***}$ & 23.22$\pm$0.12$^{***}$ & 20.07$\pm$0.16$^{***}$ & 23.66$\pm$0.10$^{***}$ & 23.79$\pm$0.06$^{***}$ \\
 &  & final & 18.29$\pm$0.26\phantom{$^{***}$} & 22.69$\pm$0.15$^{***}$ & 23.22$\pm$0.12$^{***}$ & 20.06$\pm$0.16$^{***}$ & \textbf{23.64}$\pm$0.10$^{***}$ & \underline{23.61}$\pm$0.11$^{***\dag}$ \\
\cmidrule(l){2-9}
 & Noise-free & best & \textbf{58.16}$\pm$0.63\phantom{$^{***}$} & \underline{35.43}$\pm$0.16$^{***}$ & 23.21$\pm$0.05$^{***}$ & 19.22$\pm$0.05$^{***}$ & 27.93$\pm$0.07$^{***}$ & 27.97$\pm$0.07$^{***}$ \\
 &  & final & \textbf{58.16}$\pm$0.63\phantom{$^{***}$} & \underline{35.43}$\pm$0.16$^{***}$ & 23.15$\pm$0.06$^{***}$ & 18.97$\pm$0.01$^{***}$ & 27.93$\pm$0.07$^{***}$ & 27.97$\pm$0.07$^{***}$ \\
\midrule
Butterfly & Gaussian & best & \textbf{25.28}$\pm$0.07\phantom{$^{***}$} & 24.93$\pm$0.06$^{***}$ & 22.17$\pm$0.07$^{***}$ & 18.64$\pm$0.01$^{***}$ & 24.66$\pm$0.04$^{***}$ & \underline{25.04}$\pm$0.10$^{***}$ \\
 &  & final & 20.01$\pm$0.03\phantom{$^{***}$} & 21.08$\pm$0.08$^{***}$ & 22.16$\pm$0.07$^{***}$ & 18.59$\pm$0.01$^{***}$ & \textbf{24.66}$\pm$0.04$^{***}$ & \underline{24.60}$\pm$0.05$^{***}$ \\
\cmidrule(l){2-9}
 & Poisson & best & \textbf{24.25}$\pm$0.08$^{\dag}$ & \underline{24.12}$\pm$0.06$^{***}$ & 21.96$\pm$0.06$^{***}$ & 18.63$\pm$0.01$^{***}$ & 23.26$\pm$0.06$^{***}$ & \textbf{24.25}$\pm$0.09\phantom{$^{***}$} \\
 &  & final & 18.07$\pm$0.03\phantom{$^{***}$} & 18.88$\pm$0.06$^{***}$ & 21.92$\pm$0.06$^{***}$ & 18.59$\pm$0.01$^{***}$ & \textbf{23.26}$\pm$0.06$^{***}$ & \underline{23.20}$\pm$0.06$^{***\dag}$ \\
\cmidrule(l){2-9}
 & Jitter & best & \textbf{23.06}$\pm$0.07\phantom{$^{***}$} & 22.78$\pm$0.06$^{***}$ & 21.90$\pm$0.07$^{***}$ & 19.65$\pm$0.12$^{***}$ & 22.35$\pm$0.06$^{***}$ & \underline{22.94}$\pm$0.08$^{***}$ \\
 &  & final & 16.31$\pm$0.25\phantom{$^{***}$} & 21.31$\pm$0.11$^{***}$ & 21.83$\pm$0.08$^{***}$ & 19.65$\pm$0.12$^{***}$ & \textbf{22.34}$\pm$0.05$^{***}$ & \underline{22.32}$\pm$0.06$^{***\dag}$ \\
\cmidrule(l){2-9}
 & Noise-free & best & \textbf{59.25}$\pm$0.38\phantom{$^{***}$} & \underline{37.17}$\pm$0.33$^{***}$ & 22.10$\pm$0.04$^{***}$ & 18.65$\pm$0.01$^{***}$ & 28.20$\pm$0.06$^{***}$ & 28.24$\pm$0.05$^{***}$ \\
 &  & final & \textbf{59.25}$\pm$0.38\phantom{$^{***}$} & \underline{37.17}$\pm$0.33$^{***}$ & 22.08$\pm$0.03$^{***}$ & 18.60$\pm$0.00$^{***}$ & 28.19$\pm$0.05$^{***}$ & 28.24$\pm$0.05$^{***}$ \\
\bottomrule
\end{tabular}
{}
\caption{PSNR (dB) against the clean image at $1\times$ (the training lattice), for the best epoch
(highest $1\times$ PSNR) and the final epoch, mean $\pm$ sample standard
deviation over 10 seeds. AG: the autograd penalty at the given $\lambda$;
Fixed $\sigma$: the ALPS penalty with $\sigma$ fixed at its final value. Stars:
Tukey HSD (after a repeated-measures ANOVA over seeds) against the
unregularized network on the same metric; $^{*}p<0.05$, $^{**}p<0.01$,
$^{***}p<0.001$. $^\dag$: not significantly different from the row's best
($p\ge0.05$). Bold: the highest mean in the row; underlined: the second
highest.}
\label{tab:x1}
\end{table*}
\begin{table*}[p]
\centering
\footnotesize
\setlength{\tabcolsep}{3.5pt}
\begin{tabular}{lllrrrrrr}
\toprule
Image & Condition & Iterate & Unreg. & AG $10^{-4}$ & AG $10^{-3}$ & AG $10^{-2}$ & Fixed $\sigma$ & ALPS \\
\midrule
Parrot & Gaussian & best & \textbf{24.11}$\pm$0.05\phantom{$^{***}$} & \underline{23.87}$\pm$0.04$^{***}$ & 21.85$\pm$0.08$^{***}$ & 17.40$\pm$0.01$^{***}$ & 23.59$\pm$0.04$^{***}$ & 23.77$\pm$0.05$^{***}$ \\
 &  & final & 19.27$\pm$0.10\phantom{$^{***}$} & 22.31$\pm$0.06$^{***}$ & 21.83$\pm$0.08$^{***}$ & 17.29$\pm$0.01$^{***}$ & \textbf{23.59}$\pm$0.04$^{***}$ & \underline{23.56}$\pm$0.05$^{***\dag}$ \\
\cmidrule(l){2-9}
 & Poisson & best & \textbf{23.21}$\pm$0.09\phantom{$^{***}$} & 23.12$\pm$0.08$^{**}$ & 21.82$\pm$0.05$^{***}$ & 17.39$\pm$0.02$^{***}$ & 22.25$\pm$0.07$^{***}$ & \underline{23.17}$\pm$0.08$^{\dag}$ \\
 &  & final & 17.43$\pm$0.10\phantom{$^{***}$} & 20.36$\pm$0.03$^{***}$ & 21.80$\pm$0.04$^{***}$ & 17.28$\pm$0.01$^{***}$ & \textbf{22.30}$\pm$0.05$^{***}$ & \underline{22.27}$\pm$0.05$^{***\dag}$ \\
\cmidrule(l){2-9}
 & Jitter & best & \textbf{22.64}$\pm$0.08\phantom{$^{***}$} & 22.38$\pm$0.08$^{***}$ & 21.56$\pm$0.07$^{***}$ & 19.28$\pm$0.14$^{***}$ & 22.06$\pm$0.10$^{***}$ & \underline{22.47}$\pm$0.06$^{***}$ \\
 &  & final & 16.64$\pm$0.19\phantom{$^{***}$} & 21.15$\pm$0.10$^{***}$ & 21.54$\pm$0.07$^{***}$ & 19.28$\pm$0.14$^{***}$ & \textbf{22.04}$\pm$0.10$^{***}$ & \underline{22.01}$\pm$0.09$^{***\dag}$ \\
\cmidrule(l){2-9}
 & Noise-free & best & \textbf{29.58}$\pm$0.13\phantom{$^{***}$} & \underline{27.24}$\pm$0.05$^{***}$ & 21.89$\pm$0.04$^{***}$ & 17.41$\pm$0.02$^{***}$ & 25.83$\pm$0.03$^{***}$ & 25.86$\pm$0.03$^{***}$ \\
 &  & final & \textbf{29.58}$\pm$0.13\phantom{$^{***}$} & \underline{27.24}$\pm$0.05$^{***}$ & 21.86$\pm$0.04$^{***}$ & 17.30$\pm$0.00$^{***}$ & 25.83$\pm$0.03$^{***}$ & 25.86$\pm$0.03$^{***}$ \\
\midrule
Cameraman & Gaussian & best & \textbf{24.59}$\pm$0.08\phantom{$^{***}$} & \underline{23.99}$\pm$0.04$^{***}$ & 21.84$\pm$0.04$^{***}$ & 18.65$\pm$0.05$^{***}$ & 23.94$\pm$0.04$^{***}$ & 23.86$\pm$0.04$^{***}$ \\
 &  & final & 18.98$\pm$0.11\phantom{$^{***}$} & 23.63$\pm$0.04$^{***}$ & 21.80$\pm$0.04$^{***}$ & 18.43$\pm$0.01$^{***}$ & \textbf{23.94}$\pm$0.04$^{***}$ & \underline{23.86}$\pm$0.04$^{***}$ \\
\cmidrule(l){2-9}
 & Poisson & best & \textbf{23.28}$\pm$0.08\phantom{$^{***}$} & \underline{23.11}$\pm$0.06$^{***}$ & 21.69$\pm$0.02$^{***}$ & 18.64$\pm$0.05$^{***}$ & 22.44$\pm$0.05$^{***}$ & 23.00$\pm$0.03$^{***}$ \\
 &  & final & 16.33$\pm$0.10\phantom{$^{***}$} & 20.82$\pm$0.05$^{***}$ & 21.65$\pm$0.03$^{***}$ & 18.43$\pm$0.01$^{***}$ & \textbf{22.44}$\pm$0.04$^{***}$ & \underline{22.38}$\pm$0.03$^{***\dag}$ \\
\cmidrule(l){2-9}
 & Jitter & best & \textbf{22.66}$\pm$0.09\phantom{$^{***}$} & \underline{22.46}$\pm$0.07$^{***}$ & 21.99$\pm$0.09$^{***}$ & 19.40$\pm$0.14$^{***}$ & 22.32$\pm$0.08$^{***}$ & 22.41$\pm$0.05$^{***}$ \\
 &  & final & 17.87$\pm$0.25\phantom{$^{***}$} & 21.61$\pm$0.13$^{***}$ & 21.98$\pm$0.09$^{***}$ & 19.39$\pm$0.14$^{***}$ & \textbf{22.31}$\pm$0.08$^{***}$ & \underline{22.29}$\pm$0.08$^{***\dag}$ \\
\cmidrule(l){2-9}
 & Noise-free & best & \textbf{29.77}$\pm$0.07\phantom{$^{***}$} & \underline{27.29}$\pm$0.04$^{***}$ & 21.96$\pm$0.03$^{***}$ & 18.65$\pm$0.05$^{***}$ & 25.24$\pm$0.04$^{***}$ & 25.26$\pm$0.04$^{***}$ \\
 &  & final & \textbf{29.77}$\pm$0.07\phantom{$^{***}$} & \underline{27.29}$\pm$0.04$^{***}$ & 21.92$\pm$0.04$^{***}$ & 18.44$\pm$0.01$^{***}$ & 25.24$\pm$0.04$^{***}$ & 25.26$\pm$0.04$^{***}$ \\
\midrule
Butterfly & Gaussian & best & \textbf{23.38}$\pm$0.05\phantom{$^{***}$} & 23.04$\pm$0.04$^{***}$ & 20.91$\pm$0.04$^{***}$ & 17.99$\pm$0.01$^{***}$ & 22.95$\pm$0.03$^{***}$ & \underline{23.13}$\pm$0.07$^{***}$ \\
 &  & final & 19.11$\pm$0.10\phantom{$^{***}$} & 21.85$\pm$0.03$^{***}$ & 20.90$\pm$0.05$^{***}$ & 17.95$\pm$0.01$^{***}$ & \textbf{22.95}$\pm$0.03$^{***}$ & \underline{22.93}$\pm$0.04$^{***\dag}$ \\
\cmidrule(l){2-9}
 & Poisson & best & \textbf{22.62}$\pm$0.06\phantom{$^{***}$} & 22.46$\pm$0.04$^{***}$ & 20.82$\pm$0.03$^{***}$ & 17.98$\pm$0.01$^{***}$ & 22.03$\pm$0.04$^{***}$ & \underline{22.60}$\pm$0.07$^{\dag}$ \\
 &  & final & 17.67$\pm$0.09\phantom{$^{***}$} & 20.37$\pm$0.05$^{***}$ & 20.81$\pm$0.03$^{***}$ & 17.94$\pm$0.01$^{***}$ & \textbf{22.03}$\pm$0.04$^{***}$ & \underline{22.01}$\pm$0.04$^{***\dag}$ \\
\cmidrule(l){2-9}
 & Jitter & best & \textbf{21.60}$\pm$0.05\phantom{$^{***}$} & 21.38$\pm$0.04$^{***}$ & 20.72$\pm$0.05$^{***}$ & 18.86$\pm$0.11$^{***}$ & 21.07$\pm$0.05$^{***}$ & \underline{21.51}$\pm$0.06$^{***}$ \\
 &  & final & 15.95$\pm$0.22\phantom{$^{***}$} & 20.29$\pm$0.08$^{***}$ & 20.67$\pm$0.06$^{***}$ & 18.86$\pm$0.11$^{***}$ & \textbf{21.06}$\pm$0.04$^{***}$ & \underline{21.05}$\pm$0.05$^{***\dag}$ \\
\cmidrule(l){2-9}
 & Noise-free & best & \textbf{28.53}$\pm$0.14\phantom{$^{***}$} & \underline{26.59}$\pm$0.05$^{***}$ & 20.84$\pm$0.02$^{***}$ & 18.00$\pm$0.01$^{***}$ & 24.90$\pm$0.03$^{***}$ & 24.92$\pm$0.03$^{***}$ \\
 &  & final & \textbf{28.53}$\pm$0.14\phantom{$^{***}$} & \underline{26.59}$\pm$0.05$^{***}$ & 20.82$\pm$0.02$^{***}$ & 17.96$\pm$0.00$^{***}$ & 24.90$\pm$0.03$^{***}$ & 24.92$\pm$0.03$^{***}$ \\
\bottomrule
\end{tabular}
{}
\caption{PSNR (dB) against the clean image at $2\times$, for the best epoch
(highest $1\times$ PSNR) and the final epoch, mean $\pm$ sample standard
deviation over 10 seeds. AG: the autograd penalty at the given $\lambda$;
Fixed $\sigma$: the ALPS penalty with $\sigma$ fixed at its final value. Stars:
Tukey HSD (after a repeated-measures ANOVA over seeds) against the
unregularized network on the same metric; $^{*}p<0.05$, $^{**}p<0.01$,
$^{***}p<0.001$. $^\dag$: not significantly different from the row's best
($p\ge0.05$). Bold: the highest mean in the row; underlined: the second
highest.}
\label{tab:x2}
\end{table*}
\begin{table*}[p]
\centering
\footnotesize
\setlength{\tabcolsep}{3.5pt}
\begin{tabular}{lllrrrrrr}
\toprule
Image & Condition & Iterate & Unreg. & AG $10^{-4}$ & AG $10^{-3}$ & AG $10^{-2}$ & Fixed $\sigma$ & ALPS \\
\midrule
Parrot & Gaussian & best & \textbf{23.18}$\pm$0.05\phantom{$^{***}$} & \underline{22.96}$\pm$0.03$^{***}$ & 21.23$\pm$0.07$^{***}$ & 17.15$\pm$0.01$^{***}$ & 22.75$\pm$0.03$^{***}$ & 22.88$\pm$0.04$^{***}$ \\
 &  & final & 18.99$\pm$0.09\phantom{$^{***}$} & 21.69$\pm$0.05$^{***}$ & 21.22$\pm$0.07$^{***}$ & 17.05$\pm$0.01$^{***}$ & \textbf{22.75}$\pm$0.03$^{***}$ & \underline{22.73}$\pm$0.04$^{***\dag}$ \\
\cmidrule(l){2-9}
 & Poisson & best & \textbf{22.42}$\pm$0.08\phantom{$^{***}$} & 22.33$\pm$0.07$^{**}$ & 21.22$\pm$0.04$^{***}$ & 17.14$\pm$0.02$^{***}$ & 21.61$\pm$0.07$^{***}$ & \underline{22.38}$\pm$0.07$^{\dag}$ \\
 &  & final & 17.25$\pm$0.09\phantom{$^{***}$} & 19.93$\pm$0.03$^{***}$ & 21.20$\pm$0.04$^{***}$ & 17.04$\pm$0.01$^{***}$ & \textbf{21.66}$\pm$0.04$^{***}$ & \underline{21.64}$\pm$0.04$^{***\dag}$ \\
\cmidrule(l){2-9}
 & Jitter & best & \textbf{21.91}$\pm$0.07\phantom{$^{***}$} & 21.68$\pm$0.07$^{***}$ & 20.97$\pm$0.06$^{***}$ & 18.91$\pm$0.13$^{***}$ & 21.40$\pm$0.09$^{***}$ & \underline{21.75}$\pm$0.06$^{***}$ \\
 &  & final & 16.44$\pm$0.18\phantom{$^{***}$} & 20.61$\pm$0.09$^{***}$ & 20.95$\pm$0.06$^{***}$ & 18.91$\pm$0.13$^{***}$ & \textbf{21.38}$\pm$0.09$^{***}$ & \underline{21.36}$\pm$0.08$^{***\dag}$ \\
\cmidrule(l){2-9}
 & Noise-free & best & \textbf{27.26}$\pm$0.08\phantom{$^{***}$} & \underline{25.64}$\pm$0.04$^{***}$ & 21.27$\pm$0.03$^{***}$ & 17.16$\pm$0.02$^{***}$ & 24.50$\pm$0.02$^{***}$ & 24.52$\pm$0.02$^{***}$ \\
 &  & final & \textbf{27.26}$\pm$0.08\phantom{$^{***}$} & \underline{25.64}$\pm$0.04$^{***}$ & 21.24$\pm$0.04$^{***}$ & 17.05$\pm$0.00$^{***}$ & 24.50$\pm$0.02$^{***}$ & 24.52$\pm$0.02$^{***}$ \\
\midrule
Cameraman & Gaussian & best & \textbf{23.28}$\pm$0.07\phantom{$^{***}$} & \underline{22.82}$\pm$0.04$^{***}$ & 21.04$\pm$0.03$^{***}$ & 18.24$\pm$0.05$^{***}$ & 22.76$\pm$0.03$^{***}$ & 22.70$\pm$0.03$^{***}$ \\
 &  & final & 18.62$\pm$0.10\phantom{$^{***}$} & 22.59$\pm$0.03$^{***}$ & 21.01$\pm$0.04$^{***}$ & 18.04$\pm$0.01$^{***}$ & \textbf{22.76}$\pm$0.03$^{***}$ & \underline{22.70}$\pm$0.03$^{***\dag}$ \\
\cmidrule(l){2-9}
 & Poisson & best & \textbf{22.24}$\pm$0.06\phantom{$^{***}$} & \underline{22.09}$\pm$0.04$^{***}$ & 20.92$\pm$0.02$^{***}$ & 18.23$\pm$0.04$^{***}$ & 21.56$\pm$0.04$^{***}$ & 22.00$\pm$0.02$^{***}$ \\
 &  & final & 16.13$\pm$0.10\phantom{$^{***}$} & 20.24$\pm$0.05$^{***}$ & 20.88$\pm$0.02$^{***}$ & 18.04$\pm$0.01$^{***}$ & \textbf{21.57}$\pm$0.03$^{***}$ & \underline{21.53}$\pm$0.02$^{***\dag}$ \\
\cmidrule(l){2-9}
 & Jitter & best & \textbf{21.72}$\pm$0.07\phantom{$^{***}$} & \underline{21.55}$\pm$0.06$^{***}$ & 21.16$\pm$0.08$^{***}$ & 18.92$\pm$0.12$^{***}$ & 21.44$\pm$0.06$^{***}$ & 21.51$\pm$0.04$^{***}$ \\
 &  & final & 17.54$\pm$0.23\phantom{$^{***}$} & 20.85$\pm$0.11$^{***}$ & 21.16$\pm$0.08$^{***}$ & 18.91$\pm$0.12$^{***}$ & \textbf{21.43}$\pm$0.06$^{***}$ & \underline{21.41}$\pm$0.07$^{***\dag}$ \\
\cmidrule(l){2-9}
 & Noise-free & best & \textbf{26.70}$\pm$0.03\phantom{$^{***}$} & \underline{25.18}$\pm$0.03$^{***}$ & 21.14$\pm$0.02$^{***}$ & 18.24$\pm$0.04$^{***}$ & 23.71$\pm$0.03$^{***}$ & 23.72$\pm$0.03$^{***}$ \\
 &  & final & \textbf{26.70}$\pm$0.03\phantom{$^{***}$} & \underline{25.18}$\pm$0.03$^{***}$ & 21.10$\pm$0.03$^{***}$ & 18.05$\pm$0.01$^{***}$ & 23.71$\pm$0.03$^{***}$ & 23.72$\pm$0.03$^{***}$ \\
\midrule
Butterfly & Gaussian & best & \textbf{22.36}$\pm$0.04\phantom{$^{***}$} & 22.06$\pm$0.04$^{***}$ & 20.26$\pm$0.04$^{***}$ & 17.63$\pm$0.01$^{***}$ & 22.02$\pm$0.03$^{***}$ & \underline{22.14}$\pm$0.06$^{***}$ \\
 &  & final & 18.75$\pm$0.09\phantom{$^{***}$} & 21.14$\pm$0.03$^{***}$ & 20.25$\pm$0.04$^{***}$ & 17.59$\pm$0.01$^{***}$ & \textbf{22.01}$\pm$0.03$^{***}$ & \underline{22.00}$\pm$0.03$^{***\dag}$ \\
\cmidrule(l){2-9}
 & Poisson & best & \textbf{21.74}$\pm$0.05\phantom{$^{***}$} & 21.58$\pm$0.04$^{***}$ & 20.18$\pm$0.03$^{***}$ & 17.62$\pm$0.01$^{***}$ & 21.26$\pm$0.03$^{***}$ & \underline{21.71}$\pm$0.06$^{\dag}$ \\
 &  & final & 17.41$\pm$0.08\phantom{$^{***}$} & 19.83$\pm$0.04$^{***}$ & 20.18$\pm$0.03$^{***}$ & 17.59$\pm$0.01$^{***}$ & \textbf{21.26}$\pm$0.03$^{***}$ & \underline{21.24}$\pm$0.03$^{***\dag}$ \\
\cmidrule(l){2-9}
 & Jitter & best & \textbf{20.85}$\pm$0.04\phantom{$^{***}$} & 20.65$\pm$0.04$^{***}$ & 20.09$\pm$0.05$^{***}$ & 18.42$\pm$0.10$^{***}$ & 20.39$\pm$0.04$^{***}$ & \underline{20.76}$\pm$0.05$^{***}$ \\
 &  & final & 15.74$\pm$0.21\phantom{$^{***}$} & 19.72$\pm$0.07$^{***}$ & 20.05$\pm$0.06$^{***}$ & 18.42$\pm$0.10$^{***}$ & \textbf{20.39}$\pm$0.04$^{***}$ & \underline{20.37}$\pm$0.04$^{***\dag}$ \\
\cmidrule(l){2-9}
 & Noise-free & best & \textbf{26.13}$\pm$0.09\phantom{$^{***}$} & \underline{24.82}$\pm$0.04$^{***}$ & 20.19$\pm$0.02$^{***}$ & 17.64$\pm$0.01$^{***}$ & 23.51$\pm$0.02$^{***}$ & 23.52$\pm$0.02$^{***}$ \\
 &  & final & \textbf{26.13}$\pm$0.09\phantom{$^{***}$} & \underline{24.82}$\pm$0.04$^{***}$ & 20.17$\pm$0.02$^{***}$ & 17.60$\pm$0.00$^{***}$ & 23.51$\pm$0.02$^{***}$ & 23.52$\pm$0.02$^{***}$ \\
\bottomrule
\end{tabular}
{}
\caption{PSNR (dB) against the clean image at $4\times$, for the best epoch
(highest $1\times$ PSNR) and the final epoch, mean $\pm$ sample standard
deviation over 10 seeds. AG: the autograd penalty at the given $\lambda$;
Fixed $\sigma$: the ALPS penalty with $\sigma$ fixed at its final value. Stars:
Tukey HSD (after a repeated-measures ANOVA over seeds) against the
unregularized network on the same metric; $^{*}p<0.05$, $^{**}p<0.01$,
$^{***}p<0.001$. $^\dag$: not significantly different from the row's best
($p\ge0.05$). Bold: the highest mean in the row; underlined: the second
highest.}
\label{tab:x4}
\end{table*}

\end{document}